\documentclass{article}

\usepackage{iclr2027_conference,times}

\usepackage{url}
\usepackage{booktabs}
\usepackage{amsmath,amssymb,amsthm}
\def\eqref#1{equation~\ref{#1}}
\usepackage{multirow}
\usepackage{graphicx}
\usepackage{placeins}
\makeatletter
\newcommand{\figurecaption}{\def\@captype{figure}\caption}
\makeatother
\usepackage{microtype}
\usepackage{xcolor}
\usepackage{colortbl}
\usepackage{algorithm}
\usepackage{algpseudocode}
\usepackage{listings}
\usepackage[skins,breakable,listings]{tcolorbox}
\usepackage{hyperref}

\definecolor{tableaccent}{HTML}{4F79B8}
\definecolor{tablegroup}{HTML}{EEF3FA}
\definecolor{tableours}{HTML}{F2F2F2}
\definecolor{tablebest}{HTML}{F5D5D9}
\definecolor{tablesecond}{HTML}{DCE5FA}
\definecolor{tablegain}{HTML}{009E73}
\definecolor{tableloss}{HTML}{D55E00}
\definecolor{promptaccent}{HTML}{157A6E}
\definecolor{promptbg}{HTML}{F2F8F7}
\definecolor{tocnavy}{HTML}{101B50}

\lstdefinestyle{prompt}{
  basicstyle=\rmfamily\footnotesize,
  breaklines=true,
  breakatwhitespace=true,
  columns=fullflexible,
  keepspaces=true,
  showstringspaces=false,
  aboveskip=0pt,
  belowskip=0pt
}

\newtcblisting{promptbox}[1]{
  enhanced,
  breakable,
  listing only,
  listing engine=listings,
  listing options={style=prompt},
  title={#1},
  colback=promptbg,
  colframe=promptaccent,
  colbacktitle=promptaccent,
  coltitle=white,
  fonttitle=\bfseries\small,
  boxrule=0.8pt,
  arc=1.5mm,
  outer arc=1.5mm,
  left=1.5mm,
  right=1.5mm,
  top=1.2mm,
  bottom=1.2mm,
  before skip=0.55\baselineskip,
  after skip=0.8\baselineskip
}

\newcommand{\method}{\textsc{Egas}}
\newcommand{\memory}{\mathcal{M}}
\newcommand{\clip}{\operatorname{clip}}
\newcommand{\bestcell}[1]{\cellcolor{tablebest}\textbf{#1}}
\newcommand{\secondcell}[1]{\cellcolor{tablesecond}\underline{#1}}
\newcommand{\gaincell}[1]{\textcolor{tablegain}{\raisebox{0.2ex}{\scriptsize\,+#1}}}
\newcommand{\losscell}[1]{\textcolor{tableloss}{\raisebox{0.2ex}{\scriptsize\,-#1}}}
\newtheorem{proposition}{Proposition}

\title{Generate Multiple Actions, Execute One: Experience-Guided Action Selection for LLM Agent Reinforcement Learning}

\author{\normalfont\renewcommand{\arraystretch}{0.94}\makebox[\dimexpr\textwidth-2\tabcolsep\relax][c]{\begin{tabular}[t]{@{}c@{}}
\textbf{Jiaxin Guo$^{1,*}$ \quad Haosen Dong$^{2,*}$ \quad Chenxu Zhang$^{3,*}$ \quad Muyang Yan$^{4}$}\\
\textbf{Run Liu$^{5}$ \quad Xielyu Ni$^{2}$ \quad Xin Peng$^{1}$ \quad Xiaoming Wu$^{6}$ \quad Zhen Dong$^{1,\dagger}$}\\[2pt]
{\small $^{1}$Fudan University \quad $^{2}$University of Science and Technology of China \quad $^{3}$Imperial College London}\\
{\small $^{4}$East China Normal University \quad $^{5}$Shanghai Jiao Tong University \quad $^{6}$TravelSky Technology Limited}\\[1pt]
{\footnotesize $^{*}$Equal contribution \qquad $^{\dagger}$Corresponding author \enspace \href{mailto:zhendong@fudan.edu.cn}{\texttt{zhendong@fudan.edu.cn}}}
\end{tabular}}}
\iclrfinalcopy
\hypersetup{hidelinks,
  pdftitle={Generate Multiple Actions, Execute One: Experience-Guided Action Selection for LLM Agent Reinforcement Learning},
  pdfauthor={Jiaxin Guo, Haosen Dong, Chenxu Zhang, Muyang Yan, Run Liu, Xielyu Ni, Xin Peng, Xiaoming Wu, Zhen Dong}}

\begin{document}

\maketitle
\addtocontents{toc}{\protect\setcounter{tocdepth}{-10}}

\begin{abstract}
Group-in-Group Policy Optimization (GiGPO) improves credit assignment in reinforcement learning for LLM agents by comparing the returns of actions already executed at the same state.
Comparing more candidate actions could improve action selection and provide additional learning signals.
However, directly obtaining terminal feedback for each candidate requires completing a separate downstream trajectory, which involves many additional environment interactions.
To avoid this cost, we introduce \textbf{E}xperience-\textbf{G}uided \textbf{A}ction \textbf{S}election (EGAS), a method that uses an experience pool of historical state--action outcomes to guide both action selection and policy learning.
At the state, EGAS uses the experience pool to estimate whether an alternative action could be more likely to lead to task success than the initially generated action.
When this is the case, EGAS generates additional candidates from the current policy and selects the action with the highest estimated probability of success among the initial action and candidates with sufficient
historical support. Only the selected action is executed.
EGAS then uses the experience pool to construct pairwise preferences between the selected action and unexecuted candidates.
An auxiliary objective incorporates these preferences into the base RL objective, enabling auxiliary learning from candidates not executed at the current decision.
EGAS improves held-out task success over GiGPO by 1.7--7.9 percentage points across ALFWorld, WebShop, and Sokoban.
It also reaches GiGPO's best-observed performance while using 7.3--25.0\% fewer completed training trajectories.
These results demonstrate that comparing and learning from more actions need not require executing more trajectories.
\end{abstract}

\noindent\begin{minipage}{\linewidth}
    \centering
    \includegraphics[width=0.9\linewidth]{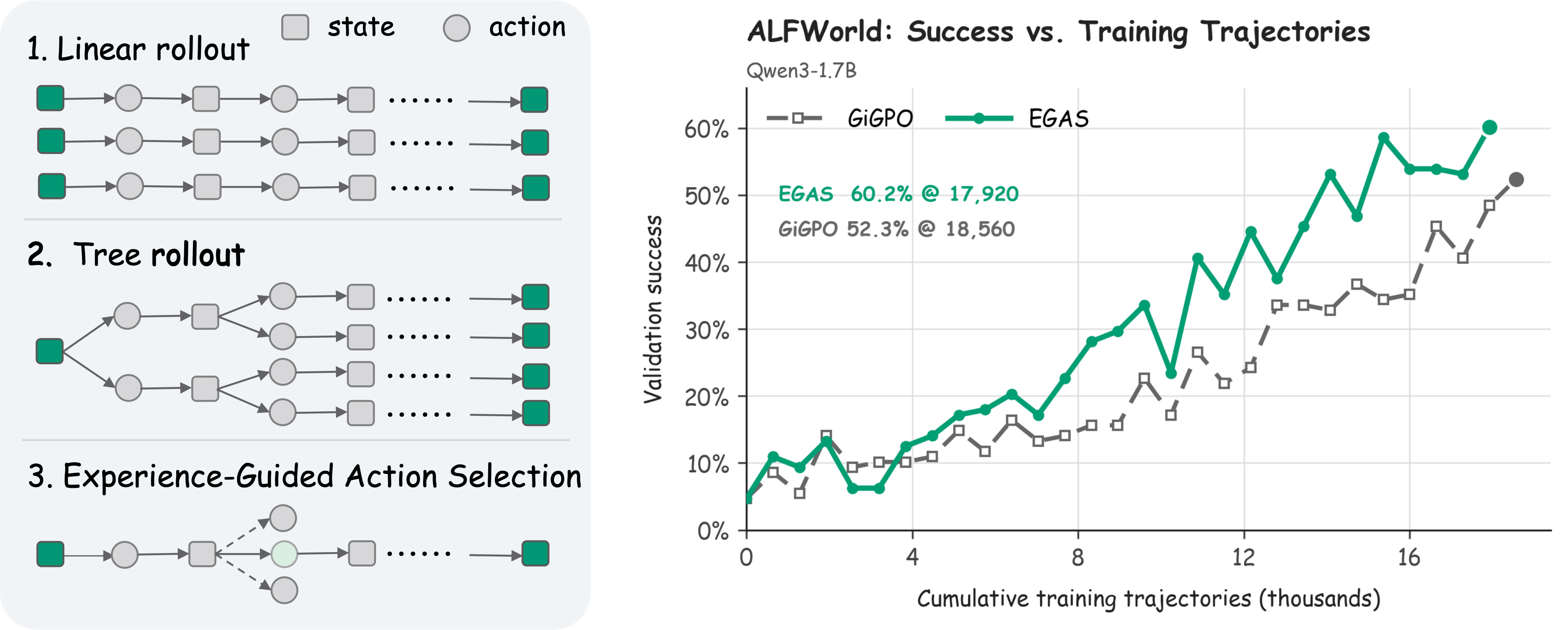}
    \figurecaption{\textbf{EGAS compares multiple actions but executes only one.}
    \emph{Left:} Linear, tree, and EGAS rollouts.
    \emph{Right:} On ALFWorld with Qwen3-1.7B-Instruct, EGAS achieves $60.2\%$ success
    with fewer training trajectories than GiGPO ($52.3\%$).}
    \label{fig:introduction}
\end{minipage}
\clearpage

\section{Introduction}
\label{sec:intro}

Large language models (LLMs) can operate as agents by interleaving reasoning, actions,
and observations~\citep{yao2022react}, enabling them to tackle tasks in interactive environments such as ALFWorld and WebShop~\citep{shridhar2020alfworld,yao2022webshop}.
Feedback and accumulated experience can improve subsequent
decisions~\citep{shinn2023reflexion,zhao2024expel}, while reinforcement learning (RL)
optimizes agent policies based on task
outcomes~\citep{feng2026retool,feng2026group}.
However, sparse terminal rewards make it difficult to assign credit to individual actions in long-horizon tasks.
Group-in-Group Policy Optimization (GiGPO) addresses this credit-assignment problem by grouping actions already executed at the same state across collected trajectories and comparing their returns~\citep{feng2026group}.
These comparisons yield step-level advantages that complement
trajectory-level advantages.

Extending these comparisons to additional candidate actions at the current state could improve action selection and
provide additional learning signals. A standard rollout, however, generates and executes
only one action per state visit.
Branching methods such as Tree-GRPO and SPARK illustrate the value
of exploring alternative actions for policy
learning~\citep{ji2026tree,wu2026spark}.
They expand multiple rollout branches from a shared state,
as shown schematically in Figure~\ref{fig:introduction} (left).
Under sparse terminal feedback,
directly obtaining a terminal outcome for each candidate requires completing a separate
downstream trajectory. In long-horizon tasks, each such trajectory can involve
many environment interactions, making it costly to evaluate every candidate.
\begin{center}
\begingroup
\setlength{\fboxsep}{9pt}
\colorbox{black!4}{\parbox{0.88\linewidth}{\centering
        {\small\bfseries\scshape Research Question}\par
        \vspace{3pt}
        \emph{Can an LLM agent compare and learn from multiple candidate actions
at a given state while executing only one of them in the environment?}}}
\endgroup
\end{center}

We introduce \method{} (Experience-Guided Action Selection), which uses an
experience pool of executed state--action pairs and their terminal task
outcomes to guide both action selection and policy learning. At each state,
the policy first generates an initial action. The pool estimates whether an
alternative could be more likely to lead to task success than this action.
When the estimate indicates potential improvement, \method{} generates
additional candidates from the current policy.  Among the initial action and
candidates with sufficient historical support, it selects the action with the
highest estimated probability of task success. Only the selected action is executed, as illustrated in
Figure~\ref{fig:introduction} (left). The pool provides evidence for comparing candidates but does not supply the candidates themselves.

The experience pool also guides policy learning.
In our main experiments, we use GiGPO as the base RL
algorithm~\citep{feng2026group} and weight its advantages according
to the estimated potential improvement over the initial actions.
This emphasizes learning from states where historical experience
suggests more room to improve action selection.
For candidates not executed at the current decision, \method{} uses experience-pool evidence to construct pairwise preferences
between each candidate and the selected action.
An auxiliary pairwise preference objective supplements the base
RL objective, allowing the policy to learn from these candidates
without requiring their own downstream trajectories.

Across ALFWorld, WebShop, and Sokoban with 1.7B and 4B models, \method{}
improves held-out success over controlled GiGPO baselines by $1.7$--$7.9$
percentage points and reaches GiGPO's best-observed performance using
$7.3$--$25.0\%$ fewer completed training trajectories. Figure~\ref{fig:introduction}
(right) shows validation success against completed training trajectories on
ALFWorld. We report both training-trajectory efficiency and rollout-collection time.

Our contributions are:
\begin{itemize}
    \item We introduce \method{}, which uses an experience pool to decide when to generate additional candidates from the current policy and to select a single action for execution.

    \item We introduce an auxiliary pairwise preference objective that
uses experience-pool evidence to compare unexecuted candidates with
the selected action, enabling learning from these candidates without
additional downstream trajectories.
    \item Across three benchmarks, \method{} improves held-out success over GiGPO by $1.7$--$7.9$ percentage points and reaches GiGPO's best-observed performance using 7.3--25.0\% fewer completed training trajectories.
\end{itemize}

\section{Related Work}
\label{sec:related}

\paragraph{Reinforcement learning for language agents.}
Language agents have been studied in embodied
environments~\citep{huang2022language,yao2022react}, web
interaction~\citep{yao2022webshop,deng2023mind2web,zhou2024webarena},
and tool use~\citep{qin2024toolllm}. AgentBench evaluates agents across
interactive environments, while AgentTuning trains agent capabilities
from interaction trajectories~\citep{liu2024agentbench,zeng2024agenttuning}.
Outcome-based RL further updates policies from completed
interactions~\citep{yao2024retroformer,feng2026retool,feng2026group}.
GRPO estimates group-relative advantages without a value
model~\citep{shao2024deepseekmath}; GiGPO combines trajectory-level and
repeated-state step-level advantages to improve credit assignment~\citep{feng2026group}.

\paragraph{Rollout allocation and candidate-action selection.}
Deliberative methods compare or refine alternative reasoning paths through
tree search, world-model planning, or self-feedback~\citep{yao2023tree,
hao2023reasoning,zhou2023language,madaan2023self}.
Adaptive rollout methods allocate sampling across tasks, states, or prefixes
based on estimated success or
informativeness~\citep{chen2026step,han20263spo,zou2026trace}, while Tree-GRPO
and SPARK expand selected branches to compare alternatives through multiple
downstream outcomes~\citep{ji2026tree,wu2026spark}.
Candidate-level methods compare actions before
commitment: SAND uses self-consistency sampling and execution-guided critiques
to train action deliberation, whereas VeGAS samples multiple actions at test
time and selects one with a separately trained
verifier~\citep{xia2025sand,singhi2026vegas}. \method{} instead uses historical
state--action outcomes to select an action for execution.

\paragraph{Experience reuse and memory for language agents.}
Language agents reuse prior trials through verbal reflection, retrieved
experience, long-term memory, skill libraries, retrospective models, or
distilled skills~\citep{shinn2023reflexion,zhao2024expel,park2023generative,
wang2023voyager,yao2024retroformer,xia2026skillrl,xie2026edge}, and their
behavior can depend strongly on how experience is stored and
retrieved~\citep{xiong2026memory}. For action-level adaptation, ReAd
learns an advantage critic from prior trajectories to refine plans, while
OLIVIA updates an inference-time decision layer from action-level
feedback~\citep{zhang2025read,yu2026olivia}. These approaches typically provide textual
guidance or use a learned value or decision model.

\section{Method}
\label{sec:method}

\subsection{Problem Setup and Overview}
\label{sec:method-overview}

\begin{figure}[!t]
    \centering
    \includegraphics[width=\linewidth]{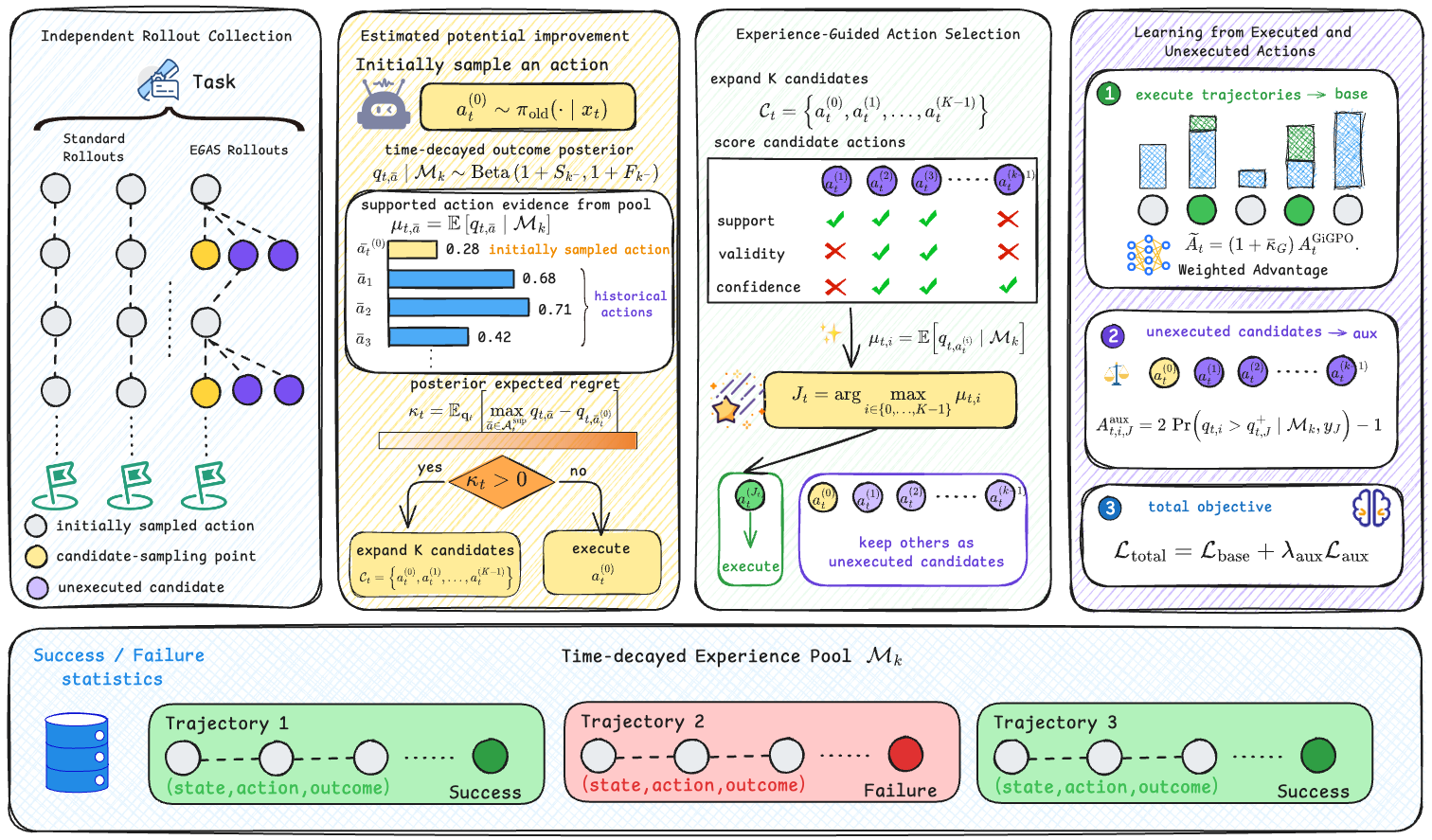}
    \caption{\textbf{Overview of \method{}.}
Historical outcomes guide selective candidate generation and action
selection. Only one action is executed at each state.
Executed trajectories are used for weighted RL updates and
experience-pool updates, while unexecuted candidates contribute
through an auxiliary pairwise preference objective.}
    \label{fig:overview}
\end{figure}
For task $u$, the policy conditions on $x_t=(u,h_t,o_t)$,
where $h_t$ is the interaction history and $o_t$ is the
current observation. At training
iteration $k$, the policy samples an
action $a_t^{(0)}\sim\pi_{\theta_k}(\cdot\mid x_t)$, which we call the initially generated action. A completed trajectory $\tau$ receives terminal
outcome $R(\tau)\in\{0,1\}$. A standard rollout executes this action without generating additional candidates at that state visit.

\method{} uses historical outcomes to guide action selection and policy learning. Within each rollout group, a fixed number of trajectories use
\method{}, while the remaining trajectories follow standard rollouts. During
rollout collection, the frozen policy $\pi_{\theta_k}$ consults an
experience pool $\memory_k$ constructed from previously executed
state--action outcomes.
The pool estimates whether an alternative could improve the probability of task success relative to the initially generated action.
When the estimate indicates potential improvement, \method{}
samples additional candidates from the same policy and selects
the action with the highest estimated success probability among
the initial action and additional candidates with sufficient
historical support. Only the selected action is executed.
Otherwise, the initially generated action is executed.
Executed trajectories are used to update the policy through a weighted base RL
objective and to update the experience pool;
unexecuted candidates contribute through an auxiliary pairwise preference
objective. Figure~\ref{fig:overview} summarizes this process, with full
algorithmic and key-construction details deferred to
Appendices~\ref{app:algorithm} and~\ref{app:memory-keys}.

\subsection{Experience-Guided Action Selection}

The experience pool can be viewed as a tabular Monte Carlo-style success critic estimated from historical rollouts, with prior smoothing and time decay. Each entry corresponds to a task $u$, a canonical
state identifier $z_t$ derived from the current environment observation, and
an executable action $a$. It stores success and failure evidence only
from trajectories in which that action was actually executed. Because the
policy evolves during training, outcomes collected under earlier policies may
become less representative of its current behavior. We therefore apply
exponential time decay to the stored evidence, giving greater weight to recent
experience~\citep{dong2026deppo}. Let $\widetilde S_k(u,z_t,a)$ and
$\widetilde F_k(u,z_t,a)$ denote the time-decayed success and failure
counts. We use a Beta posterior to model historical evidence about the
probability of task success after executing $a$ at state $z_t$ for task $u$:
\begin{equation}
    q(u,z_t,a)\mid\memory_k
    \sim \operatorname{Beta}\!\left(
        1+\widetilde S_k(u,z_t,a),\,
        1+\widetilde F_k(u,z_t,a)
    \right).
    \label{eq:posterior}
\end{equation}
Its posterior mean provides an experience-based success estimate for action
selection. We approximate the joint posterior across distinct action keys
by independent Beta distributions. Exact key construction and the
decay-and-commit update are given in Appendix~\ref{app:memory-keys}.
\method{} relies on exact matching of normalized task--state--action keys, so historical coverage depends on within-task revisitation and the observation and action representations.

Before generating additional candidates, \method{} uses historical
outcomes to assess how much a supported alternative could improve
task success relative to the initial action.
\begingroup
We define the historically supported action set for task $u$ at state $z_t$ as
\begin{equation}
    \mathcal A_t^{\mathrm{sup}}
    =\left\{
        a:\widetilde S_k(u,z_t,a)+\widetilde F_k(u,z_t,a)\ge m
    \right\},
    \label{eq:historical-support}
\end{equation}
where $m$ is the minimum historical-support threshold and $m=3$ by default.
The threshold excludes the Beta prior pseudo-counts. Throughout this paper,
``sufficient historical support'' refers to meeting this threshold.
\endgroup
Let $q_{t,a}$ abbreviate the corresponding task-success
probability in Eq.~(\ref{eq:posterior}). We define
the potential improvement over $a_t^{(0)}$ as
\begin{equation}
    \kappa_t
    =
    \mathbb E\!\left[
        \left(
            \max_{a\in\mathcal A_t^{\mathrm{sup}}}q_{t,a}
            -q_{t,a_t^{(0)}}
        \right)_{+}
        \;\middle|\;\memory_k
    \right].
    \label{eq:kappa}
\end{equation}
Here, $(v)_{+}=\max(v,0)$. We set $\kappa_t=0$ when the initially generated
action lacks sufficient support or no distinct supported alternative is
available. Thus, $\kappa_t$ measures the posterior expected positive improvement
over the initial action among historically supported actions,
accounting for uncertainty in their success probabilities.

When $\kappa_t=0$, \method{} executes the initial action without generating
additional candidates.
At a decision with $\kappa_t>0$, \method{} retains $a_t^{(0)}$ and samples
$K-1$ additional candidate actions independently from the current policy,
forming the candidate list $\mathcal C_t=(a_t^{(0)},\ldots,a_t^{(K-1)})$. The experience pool
scores the generated candidates rather than supplying actions.
Only candidates with sufficient historical support are eligible to replace
the initial action. Let
$\mathcal I_t=\{0\}\cup\{i\in\{1,\ldots,K-1\}:a_t^{(i)}\in\mathcal A_t^{\mathrm{sup}}\}$
index the initial action and eligible alternatives. \method{} selects by
posterior mean:
\begin{equation}
    \mu_{t,i}
    =\mathbb E\!\left[q_{t,a_t^{(i)}}\mid\memory_k\right],
    \qquad
    J_t=\arg\max_{i\in\mathcal I_t}\mu_{t,i}.
    \label{eq:posterior-mean-selection}
\end{equation}
If no alternative has sufficient support, $\mathcal I_t=\{0\}$ and the
initial action is retained. Only $a_t^{(J_t)}$ is executed in the environment. The remaining candidates
are not executed and receive no separate downstream rollouts.
\method{} therefore broadens the set of actions considered by the agent while
preserving single-path environment execution.

\subsection{Learning from Executed and Unexecuted Actions}

Throughout this paper, ``unexecuted candidates'' refers to candidates not selected for execution at the current decision; their task--state--action keys may have historical execution records. After a trajectory terminates, its observed outcome $y=R(\tau)$ is
used to compute base RL advantages and update the experience-pool entries of
its executed state--action pairs. Unexecuted candidates receive no candidate-specific terminal outcomes from the current rollout and do not update the experience pool. Our primary instantiation uses GiGPO, which combines
trajectory-level and state-level relative advantages to improve credit
assignment over executed trajectories~\citep{feng2026group}. The same
action-selection framework can be applied to GRPO, which we evaluate as a
supplementary setting~\citep{shao2024deepseekmath}.

We also use the estimated improvement to weight GiGPO advantages within each
state group, using the $\kappa_t$ values computed before action selection.
For a GiGPO state group $G$, let $\mathcal S_G$
contain the visits with sufficient experience-pool support. We define
\begin{equation}
    \bar\kappa_G=
        \begin{cases}
            |\mathcal S_G|^{-1}\sum_{t\in\mathcal S_G}\kappa_t,
            & \mathcal S_G\neq\varnothing,\\
            0, & \mathcal S_G=\varnothing,
        \end{cases}
    \qquad
    \widetilde A_t=(1+\bar\kappa_G)A_t^{\mathrm{GiGPO}}.
    \label{eq:weighted-advantage}
\end{equation}
Here, $A_t^{\mathrm{GiGPO}}$ denotes the combined GiGPO advantage before experience-based
weighting. The shared positive weight preserves the signs and relative
ordering of advantages within each state group, while giving greater weight
to groups with larger posterior expected improvements.
Appendix~\ref{app:group-mean} gives the corresponding derivation.

\method{} constructs auxiliary comparisons only when the trajectory containing
the selected action succeeds, i.e., $y=R(\tau)=1$. For the selected action
$a_t^{(J)}$, where $J=J_t$, we form a temporary posterior incorporating this outcome:
$q_{t,J}^{+}\mid\memory_k,y=1\sim\operatorname{Beta}(\alpha_{t,J}+1,
\beta_{t,J})$, where $(\alpha_{t,J},\beta_{t,J})$ are taken from the
experience pool. Auxiliary comparisons
consider candidates with $i\ne J_t$, including the initial action when it is
replaced, without an additional historical-support requirement. For each such
candidate $a_t^{(i)}$, write $q_{t,i}=q(u,z_t,a_t^{(i)})$. We then construct
the soft pairwise preference signal
\begin{equation}
    A_{t,iJ}^{\mathrm{aux}}
    =
    2\Pr(q_{t,i}>q_{t,J}^{+}\mid\memory_k,y=1)-1.
    \label{eq:ppa-target}
\end{equation}
Positive and negative values respectively encourage and discourage the
unexecuted candidate, while values near zero provide little directional
preference. The selected action serves as the comparison reference and is
trained through the base RL objective.

For clarity, we present the unclipped surrogate losses:
\begin{equation}
    \mathcal L_{\mathrm{base}}(\theta)
    =-\mathbb E_{\mathrm{base}}\!\left[
        r_{t,\ell}(\theta)\,\widetilde A_t
    \right],
    \qquad
    \mathcal L_{\mathrm{aux}}(\theta)
    =-\mathbb E_{\mathrm{aux}}\!\left[
        r_{t,i,\ell}(\theta)\,A_{t,iJ}^{\mathrm{aux}}
    \right].
    \label{eq:policy-losses}
\end{equation}
Here, $r$ denotes the token-level probability ratio between the current policy
and the frozen policy used to generate candidates, and $\ell$ indexes tokens.
The two expectations separately
average over valid response tokens in executed trajectories and executable-action
tokens of unexecuted candidates, respectively.
In practice, we use a clipped policy objective~\citep{schulman2017proximal}
with dual clipping for negative advantages~\citep{ye2020mastering};
Appendix~\ref{app:policy-clipping} gives the clipped losses and parameters.
The total training objective combines the two losses:
\begin{equation}
    \mathcal L_{\mathrm{total}}
    =
    \mathcal L_{\mathrm{base}}
    +
    \lambda_{\mathrm{aux}}
    \mathcal L_{\mathrm{aux}},
    \qquad
    \lambda_{\mathrm{aux}}=\frac{\lambda_0}{K}.
    \label{eq:total-loss}
\end{equation}
In the primary experiments, $\mathcal L_{\mathrm{base}}$ uses the weighted
GiGPO advantages defined above. Here, $\lambda_0$ controls the base strength
of auxiliary learning. We use a small auxiliary coefficient to prioritize
learning from observed trajectory outcomes. The two losses are normalized
separately so that auxiliary tokens do not change the normalization of the
base objective. Appendix~\ref{app:ppa-weight} specifies the coefficient scaling,
and Appendix~\ref{app:algorithm} presents the complete training procedure.

\section{Experiments}
\label{sec:experiments}

\subsection{Experimental Setup}
\label{sec:experimental-setup}

\paragraph{Benchmarks and backbones.}
We evaluate on ALFWorld, WebShop, and Sokoban. ALFWorld tests long-horizon
household planning through text interaction~\citep{shridhar2020alfworld};
WebShop requires search, attribute grounding, and navigation in a simulated
product catalog~\citep{yao2022webshop}; and Sokoban provides procedurally
generated planning problems in which local moves can be
irreversible~\citep{racaniere2017imagination,schrader2018gymsokoban}. The text-based experiments use
Qwen3-1.7B-Instruct and Qwen3-4B-Instruct-2507~\citep{qwen2025qwen3}, while
Sokoban uses Qwen3-VL-4B-Instruct~\citep{qwen2025qwen3vl}.

\paragraph{Baselines and controlled training.}
The main comparison covers prompting, group-relative RL, skill-augmented RL,
and self-distillation baselines. GiGPO is our primary baseline.
\method{} extends it with experience-guided action selection, advantage
weighting, and auxiliary preference learning. Each controlled comparison
uses the same backbone, training budget, and
evaluation protocol; GRPO+\method{} additionally tests compatibility with
another base RL objective.

\paragraph{Training and evaluation protocol.}
We evaluate frozen checkpoints on held-out tasks,
measuring the learned policy without test-time action selection. The primary
metric is task success, with normalized reward additionally reported for
WebShop. We measure trajectory efficiency by completed training trajectories
entering the main policy update. Appendix~\ref{app:implementation} details the protocol.
Appendix~\ref{app:multi-seed} reports six-seed main comparisons and three-seed component ablations.

\begin{figure}[!t]
    \centering
    \includegraphics[width=0.9\linewidth]{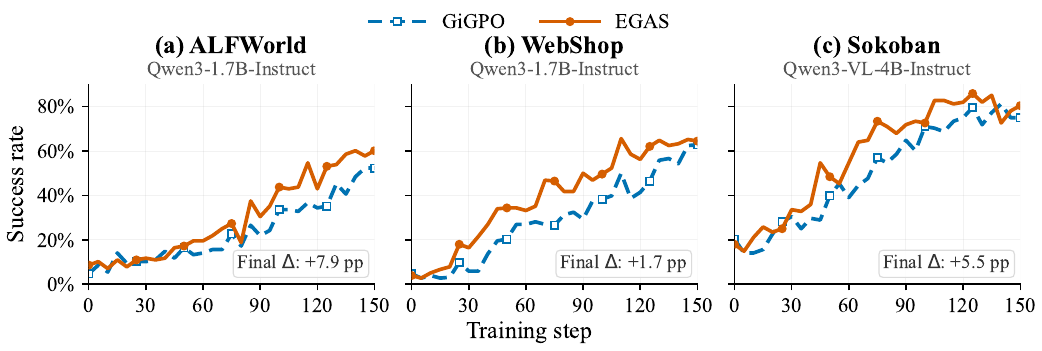}
    \caption{Held-out success for GiGPO and \method{}
    on ALFWorld, WebShop, and Sokoban.}
    \label{fig:training-success}
\end{figure}

\subsection{EGAS Improves the Learned Policy}
\label{sec:main-results}

\textbf{\method{} improves learned-policy performance across environments and
model scales.} Table~\ref{tab:main} and Figure~\ref{fig:sokoban-main} show that,
relative to GiGPO, \method{} improves success by $6.3$--$7.9$ percentage points
on ALFWorld, $1.7$--$2.4$ points on WebShop, and $5.5$ points on Sokoban.
GRPO+\method{} also improves the aggregate metrics over GRPO, demonstrating compatibility with another base RL objective.
\begingroup
\begin{figure}[H]
\centering

\begin{minipage}[t]{0.47\textwidth}
    \vspace{0pt}
    \centering
    \makebox[\linewidth][c]{\includegraphics[width=0.75\linewidth]
        {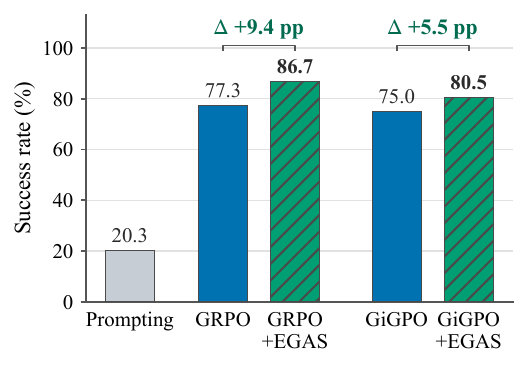}}
    \figurecaption{
        Sokoban success with Qwen3-VL-4B-Instruct.
    }
    \label{fig:sokoban-main}
\end{minipage}
\hfill
\begin{minipage}[t]{0.46\textwidth}
    \vspace{0pt}
    \centering
    \makebox[\linewidth][c]{\includegraphics[width=0.85\linewidth]
        {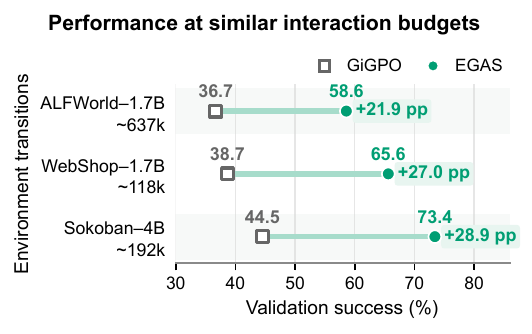}}
    \figurecaption{
        Validation success at nearly matched environment-transition budgets.
    }
    \label{fig:budget-matched-snapshots}
\end{minipage}

\end{figure}
\endgroup

\textbf{\method{} reaches GiGPO’s best-observed performance in fewer training steps.}
Figure~\ref{fig:training-success} also shows higher final success across all three environments.

\begin{table}[t]
\caption{ALFWorld success (\%) by task type and on average, and WebShop
normalized score and success (\%). Pink bold and blue underlining denote the
best and second-best results within each model block; colored values beside
aggregate \method{} results give absolute percentage-point changes over the
corresponding base objective.}
\label{tab:main}
\centering
\footnotesize
\renewcommand{\arraystretch}{1.04}
\setlength{\tabcolsep}{1.25pt}
\begin{tabular}{@{}llrrrrrrccc@{}}
\toprule
\multirow{2}{*}{Type} & \multirow{2}{*}{Method}
& \multicolumn{7}{c}{ALFWorld success (\%)}
& \multicolumn{2}{c}{WebShop} \\
\cmidrule(lr){3-9}\cmidrule(lr){10-11}
& & Pick & Look & Clean & Heat & Cool & Pick2 & Avg. & Score & Succ. \\
\midrule
\rowcolor{tablegroup}
\multicolumn{11}{l}{\textcolor{tableaccent}{\itshape Qwen3-1.7B-Instruct}} \\
\multirow{2}{*}{Prompting}
& Vanilla & 25.0 & 22.2 & 3.1 & 0.0 & 21.4 & 4.2 & 12.5 & 46.5 & 4.7 \\
& Skill-Prompt*~\citep{lu2026self} & 10.3 & 50.0 & 16.1 & 0.0 & 0.0 & 5.0 & 9.4 & 23.0 & 2.3 \\
\cmidrule(lr){1-11}
\multirow{9}{*}{RL Training}
& GRPO~\citep{shao2024deepseekmath} & 60.0 & 9.1 & 33.3 & 15.0 & 17.4 & 20.8 & 30.5 & 69.9 & 47.7 \\
& Skill-GRPO~\citep{lu2026self} & 27.6 & \secondcell{54.5} & 22.7 & 27.3 & 0.0 & 19.2 & 21.1 & 73.4 & 46.1 \\
& GRPO+OPSD~\citep{lu2026self} & 38.2 & 50.0 & 30.8 & 28.6 & 30.0 & 21.1 & 32.0 & 70.7 & 38.3 \\
& Skill-SD~\citep{wang2026skill} & 52.9 & 37.5 & 69.2 & 42.9 & \bestcell{60.0} & \bestcell{36.8} & 52.3 & \bestcell{81.8} & 53.9 \\
& RLSD~\citep{yang2026self} & 50.0 & 37.5 & 61.5 & 19.0 & 50.0 & 21.1 & 42.2 & 74.0 & 50.8 \\
& SDAR~\citep{lu2026self} & 73.5 & 25.0 & \bestcell{76.9} & 33.3 & 40.0 & \bestcell{36.8} & \secondcell{53.9} & 76.8 & 58.6 \\
& GiGPO~\citep{feng2026group} & \secondcell{75.0} & \bestcell{55.6} & 62.5 & 7.7 & 48.4 & \secondcell{35.7} & 52.3 & \secondcell{80.6} & \secondcell{62.8} \\
\rowcolor{tableours}
& \textbf{GRPO+\method{}} & 57.1 & 9.1 & 73.3 & \secondcell{45.0} & 26.1 & 25.0
& 41.4\gaincell{10.9} & 72.4\gaincell{2.5} & 48.1\gaincell{0.4} \\
\rowcolor{tableours}
& \textbf{GiGPO+\method{}} & \bestcell{80.0} & 45.5 & \secondcell{73.9} & \bestcell{47.4} & \secondcell{53.3} & 30.0
& \bestcell{60.2\gaincell{7.9}} & 80.2\losscell{0.4} & \bestcell{64.5\gaincell{1.7}} \\
\addlinespace[1pt]
\rowcolor{tablegroup}
\multicolumn{11}{l}{\textcolor{tableaccent}{\itshape Qwen3-4B-Instruct-2507}} \\
Prompting
& Vanilla & 53.3 & 0.0 & 0.0 & 15.4 & 3.7 & 0.0 & 14.8 & 30.6 & 8.6 \\
\cmidrule(lr){1-11}
\multirow{5}{*}{RL Training}
& GRPO~\citep{shao2024deepseekmath} & 75.0 & 27.8 & 25.0 & 15.4 & 25.8 & 28.6 & 35.9 & 58.8 & 49.6 \\
& SkillRL~\citep{xia2026skillrl} & \secondcell{90.0} & \secondcell{63.6} & \bestcell{92.3} & 42.9 & 52.0 & 40.9 & \secondcell{67.2} & \secondcell{89.4} & 75.7 \\
& GiGPO~\citep{feng2026group} & 82.8 & \bestcell{69.2} & 40.0 & \bestcell{68.8} & \bestcell{62.5} & \secondcell{65.5} & 64.8 & 86.1 & \secondcell{78.1} \\
\rowcolor{tableours}
& \textbf{GRPO+\method{}} & 78.6 & 33.3 & 41.7 & 46.2 & 41.9 & 57.1
& 48.4\gaincell{12.5} & 83.1\gaincell{24.3} & 65.6\gaincell{16.0} \\
\rowcolor{tableours}
& \textbf{GiGPO+\method{}} & \bestcell{100.0} & 53.9 & \secondcell{56.5} & \secondcell{58.3} & \secondcell{61.3} & \bestcell{76.2}
& \bestcell{71.1\gaincell{6.3}} & \bestcell{89.6\gaincell{3.5}} & \bestcell{80.5\gaincell{2.4}} \\
\bottomrule
\end{tabular}
\end{table}

\subsection{EGAS Uses Training Trajectories More Effectively}
\label{sec:interaction-efficiency}

\textbf{\method{} learns more effectively from completed training trajectories.}
Table~\ref{tab:efficiency} reports normalized area under the curve (AUC) over a common
training-trajectory budget and the number of trajectories needed to first
reach GiGPO's best-observed success. Across all five settings, \method{}
improves normalized AUC by $2.9$--$10.7$ percentage points and reaches the
target with $7.3$--$25.0\%$ fewer trajectories. Over the same number of
training updates, cumulative rollout-collection time increases by a median
of $10.8\%$ across settings (range: $2.7$--$20.4\%$).

\begin{table}[b]
\caption{Training-trajectory efficiency. Normalized AUC is the area under the held-out success curve plotted against cumulative completed training trajectories, divided by the shared trajectory budget of each GiGPO--\method{} pair. $s^\star$ denotes GiGPO's best-observed success; Reduction is the relative decrease in completed training trajectories required to first reach $s^\star$; and Rollout-time $\Delta$ is the relative change in cumulative rollout-collection time over the same number of training updates.}
\label{tab:efficiency}
\centering
\footnotesize
\setlength{\tabcolsep}{1.8pt}
\begin{tabular}{@{}lrrrrrrrr@{}}
\toprule
\multirow{2}{*}{Setting}
& \multirow{2}{*}{$s^\star$ (\%)}
& \multicolumn{3}{c}{Normalized AUC (\%)}
& \multicolumn{3}{c}{Trajectories to $s^\star$ (k)}
& \multirow{2}{*}{Rollout-time $\Delta$ (\%)} \\
\cmidrule(lr){3-5}\cmidrule(lr){6-8}
& & GiGPO & \method{} & $\Delta$ (pp) & GiGPO & \method{} & Reduction (\%) & \\
\midrule
ALFWorld--1.7B & 52.3 & 23.4 & 31.4 & $+8.0$ & 18.6 & 14.1 & $+24.1$ & $+2.7$ \\
ALFWorld--4B & 68.0 & 40.3 & 43.2 & $+2.9$ & 17.9 & 16.6 & $+7.3$ & $+10.8$ \\
WebShop--1.7B & 62.8 & 27.9 & 38.6 & $+10.7$ & 18.6 & 14.1 & $+24.1$ & $+13.0$ \\
WebShop--4B & 82.4 & 61.1 & 67.2 & $+6.1$ & 16.6 & 13.4 & $+19.2$ & $+5.3$ \\
Sokoban--4B & 81.3 & 49.5 & 57.9 & $+8.3$ & 35.8 & 26.9 & $+25.0$ & $+20.4$ \\
\bottomrule
\end{tabular}
\end{table}

\textbf{\method{} achieves higher success at similar interaction budgets.}
Because trajectories can differ in length,
Figure~\ref{fig:budget-matched-snapshots} also compares checkpoints whose
cumulative executed environment transitions differ by less than $1\%$. At
approximately $637$k ALFWorld, $118$k WebShop, and $192$k Sokoban transitions,
\method{} improves validation success over GiGPO by $21.9$, $27.0$, and $28.9$
percentage points, respectively.

\subsection{Historical Experience Supports Selective Action Replacement}
\label{sec:mechanism-analysis}

\begin{figure}[H]
    \centering
    \includegraphics[width=\linewidth,trim=0 3pt 0 0,clip]{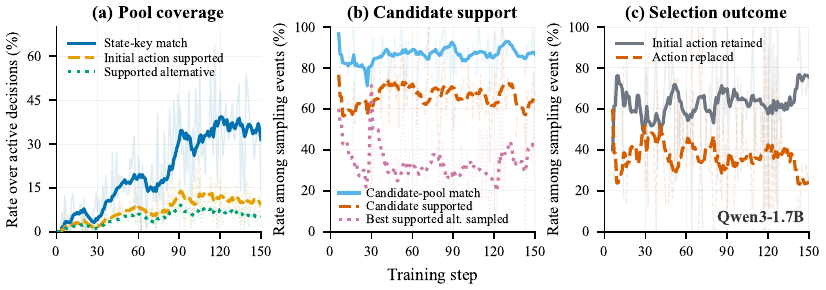}
    \caption{Experience-guided selection dynamics on ALFWorld with Qwen3-1.7B-Instruct. (a) Coverage of active decisions by the experience pool.
    (b) Candidate support among decisions where additional candidates are
    sampled. (c) The proportions of these decisions that retain or replace the
    initially sampled action.}
    \label{fig:mechanism-chain}
\end{figure}

\textbf{Experience-pool coverage increases during training.}
Figure~\ref{fig:mechanism-chain}(a) shows that the state-key match
rate generally increases, along with the fractions of decisions
with historical support for the initial action or a distinct
alternative. Among decisions where additional candidates are
generated, candidate matching and support rates remain high
(panel b). Thus, newly generated candidates often have historical
outcome evidence available for comparison.

\textbf{Generating additional candidates does not always lead
to action replacement.}
Figure~\ref{fig:mechanism-chain}(c) shows both retention and
replacement of the initial action after additional candidates
are generated. This is consistent with selecting among the
initial action and historically supported alternatives,
rather than replacing the initial action whenever sampling
is expanded.

\subsection{Ablations and Sensitivity Analysis}
\label{sec:ablations-sensitivity}

\begin{figure}[t]
    \centering
    \begin{minipage}[t]{0.49\linewidth}
    \centering
    \includegraphics[width=\linewidth]{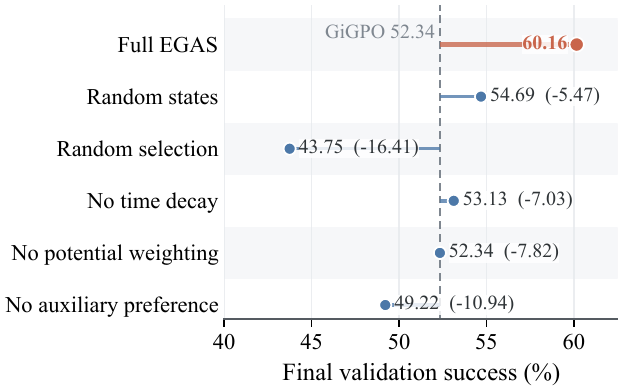}
    \vspace{-1.2ex}

    {\footnotesize\textbf{(a) Component ablations}}
    \end{minipage}
    \hfill
    \begin{minipage}[t]{0.49\linewidth}
    \centering
    \includegraphics[width=\linewidth]{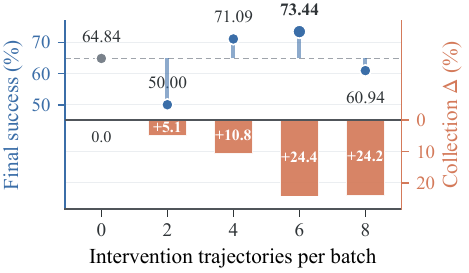}
    \vspace{-1.2ex}

    {\footnotesize\textbf{(b) Intervention allocation}}
    \end{minipage}

    \vspace{0.8ex}
    \begin{minipage}[t]{0.49\linewidth}
    \centering
    \includegraphics[width=\linewidth]{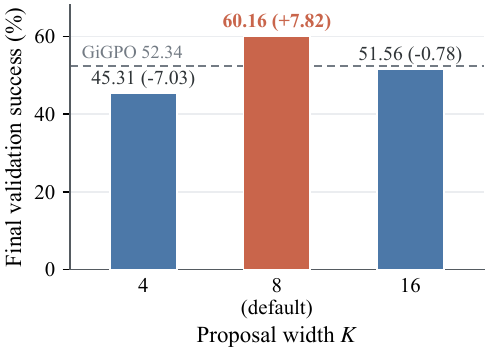}
    \vspace{-1.2ex}

    {\footnotesize\textbf{(c) Candidate-set size $K$}}
    \end{minipage}
    \hfill
    \begin{minipage}[t]{0.49\linewidth}
    \centering
    \includegraphics[width=\linewidth]{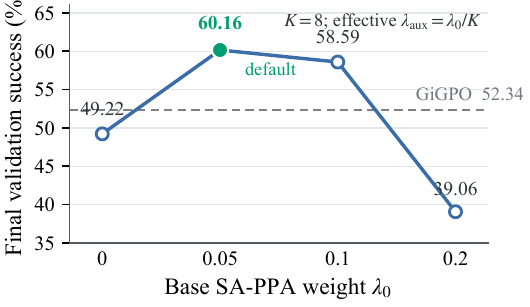}
    \vspace{-1.2ex}

    {\footnotesize\textbf{(d) Base auxiliary weight $\lambda_0$}}
    \end{minipage}
    \caption{Ablations and sensitivity analysis on ALFWorld. (a) Component ablations. (b) Final success and rollout-collection overhead as the
    number of EGAS-enabled trajectories varies. (c) Candidate-set-size
    sensitivity. (d) Sensitivity to the base auxiliary weight, with
    $\lambda_{\mathrm{aux}}=\lambda_0/K$. Panels (a), (c), and (d) use
    Qwen3-1.7B-Instruct, while Panel (b) uses Qwen3-4B-Instruct-2507.
    Parenthesized changes are relative to full \method{} in (a) and GiGPO in (c).}
    \label{fig:ablation-suite}
\end{figure}

\textbf{Both experience-guided action selection and auxiliary learning
contribute to the gains.} In Figure~\ref{fig:ablation-suite}(a), random
candidate selection causes the largest drop relative to full \method{}, at
$16.4$ percentage points, while randomly choosing candidate-sampling states
reduces success by $5.5$ points. Removing the auxiliary preference objective
lowers success by $10.9$ points, showing its contribution beyond action
selection and advantage weighting. Removing advantage weighting or time decay
reduces success by $7.8$ and $7.0$ points, respectively. These results support
using historical outcomes both to guide action selection and to construct
learning signals for unexecuted candidates.

\textbf{Applying \method{} to more trajectories does not consistently
improve success.} Figure~\ref{fig:ablation-suite}(b) shows that applying
\method{} to four of the eight trajectories reaches $71.1\%$ success with
$10.8\%$ rollout-collection overhead,
whereas six reach the highest success of $73.4\%$ but raise the overhead to
$24.4\%$. Applying \method{} to all eight lowers success to $60.9\%$ with
$24.2\%$ overhead. Applying experience-guided selection to every trajectory
may concentrate executed actions on choices favored by the pool, reducing
the diversity of collected experience. Retaining standard rollouts may
mitigate this effect. We use four EGAS-enabled trajectories by default, as increasing this number to six gains 2.3 percentage points in success but more than doubles the rollout-collection overhead.

\textbf{$K=8$ and $\lambda_0=0.05$ achieve the highest success in their
respective sweeps.}
Figure~\ref{fig:ablation-suite}(c) shows that $K=8$ reaches $60.2\%$ success,
compared with $45.3\%$ at $K=4$ and $51.6\%$ at $K=16$.
This sweep fixes $\lambda_0=0.05$, so increasing \(K\) changes both the candidate count and the auxiliary coefficient $\lambda_{\mathrm{aux}}=\lambda_0/K$. The decline at \(K=16\) may reflect a weaker auxiliary learning signal that is not offset by gains from additional candidates.
At $K=8$, increasing $\lambda_0$ from $0.05$ to $0.2$ reduces success from
$60.2\%$ to $39.1\%$ (Figure~\ref{fig:ablation-suite}(d)). A larger auxiliary
coefficient may amplify errors in preferences inferred from historical
outcomes, reducing the benefit of auxiliary learning.

\section{Conclusion}
\label{sec:conclusion}

We introduced \method{} to compare and learn from multiple candidate actions
while executing only one at each state visit. Historical state--action
outcomes guide action selection and advantage weighting, while an auxiliary
preference objective enables learning from unexecuted candidates. Across
ALFWorld, WebShop, and Sokoban, \method{} improves held-out task success over
GiGPO by $1.7$--$7.9$ percentage points and reaches GiGPO's best-observed
performance with fewer completed training trajectories. These findings show that historical execution feedback can support auxiliary learning from candidates not executed at the current decision, without requiring separate candidate-specific downstream trajectories.

\subsection*{Reproducibility Statement}

Section~\ref{sec:method} specifies the EGAS method and learning objectives, and
Section~\ref{sec:experimental-setup} describes the benchmarks, baselines, and
evaluation protocol. The appendix provides the complete training algorithm
(Appendix~\ref{app:algorithm}), implementation settings and dataset splits
(Appendix~\ref{app:implementation}), experience-pool key construction and
normalization (Appendix~\ref{app:memory-keys}), environment prompts
(Appendix~\ref{app:prompts}), and multi-seed results
(Appendix~\ref{app:multi-seed}).

\subsection*{AI Use Statement}

Generative AI tools were used to assist with language editing and literature search, and to generate parts of the code. All AI-assisted material was manually reviewed and verified by the authors, who take full responsibility for the technical content, experiments, and reported results.

\subsubsection*{Acknowledgments}

This work was supported by the National Natural Science Foundation of China (Grant No.~92682112).

\clearpage
\appendix
\addtocontents{toc}{\protect\setcounter{tocdepth}{2}}
\begingroup
\color{tocnavy}
\renewcommand{\contentsname}{\textcolor{black}{Table of Contents}}
\tableofcontents
\endgroup
\clearpage

\section{Complete Training Algorithm}
\label{app:algorithm}

Algorithm~\ref{alg:cera-training} summarizes the complete training loop for
the primary GiGPO+\method{} instantiation. It specifies how standard and
EGAS-enabled rollouts are collected, how one candidate action is selected for
execution, how unexecuted candidates are retained for auxiliary learning, and
when executed outcomes update the experience pool.

\begin{algorithm}[h]
\caption{Primary GiGPO+\method{} Training Procedure}
\label{alg:cera-training}
\begin{algorithmic}[1]
\Require Training tasks $\mathcal D$; initial policy $\pi_{\theta_0}$;
experience pool $\memory_0$; updates $T$; candidate-set size $K$; minimum
support $m$; maximum action replacements $B_{\mathrm{int}}$ per EGAS-enabled
trajectory; base auxiliary weight $\lambda_0$
\Ensure Trained policy $\pi_{\theta_T}$
\For{$k=0,\ldots,T-1$}
    \State $\pi_{\mathrm{old}}\gets\pi_{\theta_k}$; freeze $\pi_{\mathrm{old}}$
    and keep $\memory_k$ read-only
    \State $\lambda_{\mathrm{aux}}\gets\lambda_0/K$
    \Statex \textbf{1. Standard rollout collection}
    \State $(\mathcal B_{\mathrm{exec}},\mathcal P_k)
    \gets\Call{CollectStandard}{\pi_{\mathrm{old}},\mathcal D}$
    \Comment{execute each initially sampled action}
    \State $\mathcal U_k\gets\varnothing$
    \Comment{candidate records for auxiliary learning}
    \Statex \textbf{2. EGAS-enabled rollout collection}
    \ForAll{EGAS-enabled trajectories sampled from $\mathcal D$}
        \State initialize trajectory $\tau\gets\varnothing$ and used budget
        $b\gets0$
        \While{$\tau$ is active}
            \State observe $x_t$ and its environment anchor
            $o_t^{\mathrm{anchor}}$; compute
            $z_t=\phi(o_t^{\mathrm{anchor}})$
            \State sample $r_t^{(0)}\sim\pi_{\mathrm{old}}(\cdot\mid x_t)$ and
            extract $a_t^{(0)}=\operatorname{Exec}(r_t^{(0)})$
            \State form $\mathcal A_t^{\mathrm{sup}}$ and compute $\kappa_t$
            from $\memory_k$ using Eq.~(\ref{eq:kappa})
            \State $J_t\gets0$ and $\mathcal C_t\gets\{a_t^{(0)}\}$
            \If{$\kappa_t>0$ and $b<B_{\mathrm{int}}$}
                \State sample $r_t^{(1)},\ldots,r_t^{(K-1)}$ from
                $\pi_{\mathrm{old}}(\cdot\mid x_t)$
                \State extract and deduplicate executable actions to form
                $\mathcal C_t$
                \State compute candidate posterior means and select $J_t$
                using Eq.~(\ref{eq:posterior-mean-selection})
            \EndIf
            \State execute only $a_t^{(J_t)}$ and append the observed
            transition to $\tau$
            \ForAll{$i$ such that $a_t^{(i)}\in\mathcal C_t$ and $i\neq J_t$}
                \State add $(x_t,z_t,r_t^{(i)},a_t^{(i)},a_t^{(J_t)},
                \operatorname{id}(\tau))$ to $\mathcal U_k$
            \EndFor
            \If{$J_t\neq0$}
                \State $b\gets b+1$
            \EndIf
        \EndWhile
        \State assign $y=R(\tau)$ to the executed transitions in $\tau$
        \State add $\tau$ to $\mathcal B_{\mathrm{exec}}$ and stage its
        executed state--action outcomes in $\mathcal P_k$
    \EndFor
    \Statex \textbf{3. Policy learning and memory update}
    \State compute $A^{\mathrm{GiGPO}}$ from $\mathcal B_{\mathrm{exec}}$ and
    apply the group-mean weight in Eq.~(\ref{eq:weighted-advantage})
    \State construct $\mathcal L_{\mathrm{aux}}$ using
    Eq.~(\ref{eq:ppa-target}) from records in $\mathcal U_k$ whose associated
    executed trajectory succeeds ($y=1$)
    \State update $\theta_k$ with $\mathcal L_{\mathrm{total}}$ in
    Eq.~(\ref{eq:total-loss}) to obtain $\theta_{k+1}$
    \If{the optimizer step succeeds}
        \State $\memory_{k+1}\gets\Call{DecayAndCommit}{\memory_k,\mathcal P_k}$
        \Comment{executed outcomes only}
    \Else
        \State $\memory_{k+1}\gets\memory_k$
    \EndIf
\EndFor
\State \Return $\pi_{\theta_T}$
\end{algorithmic}
\end{algorithm}

Standard and EGAS-enabled trajectories occupy separate rollout subsets in our
implementation. Within an EGAS-enabled trajectory, additional candidate
sampling may recur until $B_{\mathrm{int}}$ selected actions differ from their
initially sampled actions; retaining the initially sampled action leaves the
budget unchanged. The experience pool remains fixed during rollout collection
and loss construction. Staged outcomes from executed state--action pairs are
committed only after a successful optimizer step; unexecuted candidates never
update the pool. For the supplementary GRPO+\method{} setting, only the base RL
objective is replaced; action selection, auxiliary learning, and experience-pool
updates remain unchanged.

\section{Properties and Design Analysis}
\label{sec:theory}

We analyze potential-improvement weighting, the auxiliary preference signal,
coefficient scaling, and time decay.

\subsection{Properties of Potential-Improvement Weighting}
\label{app:group-mean}

\begin{proposition}[Range and sign preservation]
\label{prop:bounds}
For any experience-pool snapshot and supported action set,
$0\le\kappa_t\le1$.
Consequently, $0\le\bar\kappa_G\le1$ for every GiGPO state group $G$,
including the convention $\bar\kappa_G=0$ when no supported visit is
available. The group weight therefore satisfies
$1\le1+\bar\kappa_G\le2$, and
$\operatorname{sign}(\widetilde A_t)
=\operatorname{sign}(A_t^{\mathrm{GiGPO}})$ whenever the base advantage is
nonzero.
\end{proposition}

\begin{proof}
If the initially sampled action lacks sufficient support or no distinct
supported alternative is available, $\kappa_t=0$ by definition. Otherwise,
$\mathcal A_t^{\mathrm{sup}}$ contains $a_t^{(0)}$, and every Beta draw lies
in $[0,1]$. Hence
$\max_{a\in\mathcal A_t^{\mathrm{sup}}}q_{t,a}-q_{t,a_t^{(0)}}$ is
nonnegative and at most one. Taking the positive part and expectation therefore
gives $0\le\kappa_t\le1$. Any average $\bar\kappa_G$ of supported scores lies
in the same interval, and the empty-set convention also gives zero. Thus
$1\le1+\bar\kappa_G\le2$. Because this group weight is strictly positive,
multiplication preserves the sign of every nonzero base advantage.
\end{proof}

The shared multiplier preserves advantage signs and increases their
magnitudes by at most a factor of two.

Consider a GiGPO state group $G$ with $n_G$ visits and base advantages $\{A_t^{\mathrm{GiGPO}}:t\in G\}$. Whenever the base within-group normalization is centered,
\begin{equation}
    \frac{1}{n_G}\sum_{t\in G}A_t^{\mathrm{GiGPO}}=0.
    \label{eq:base-group-centering}
\end{equation}
The group-mean rule in~\eqref{eq:weighted-advantage} applies the same factor $w_G=1+\bar\kappa_G$ to every visit. It therefore retains this property:
\begin{equation}
    \frac{1}{n_G}\sum_{t\in G}\widetilde A_t
    =
    w_G\frac{1}{n_G}\sum_{t\in G}A_t^{\mathrm{GiGPO}}
    =0.
    \label{eq:group-mean-centering}
\end{equation}
It also preserves the ordering and ratios of nonzero advantages within the
group. By contrast, per-visit weighting gives
$\widetilde A_t^{\mathrm{visit}}=(1+\kappa_t)A_t^{\mathrm{GiGPO}}$ and hence
\begin{equation}
\begin{split}
    \frac{1}{n_G}\sum_{t\in G}\widetilde A_t^{\mathrm{visit}}
    &=
    \frac{1}{n_G}\sum_{t\in G}\kappa_t A_t^{\mathrm{GiGPO}}\\
    &=
    \operatorname{Cov}_G\!\left(\kappa_t,A_t^{\mathrm{GiGPO}}\right),
\end{split}
\label{eq:per-visit-centering}
\end{equation}
where the second equality uses~\eqref{eq:base-group-centering} and the
empirical covariance with denominator $n_G$. This term is generally nonzero
when the potential-improvement estimate varies within the group and correlates
with its realized advantages. Per-visit weighting can therefore alter the
comparison constructed by GiGPO's group normalization, rather than only
changing the strength assigned to that group.

Group-mean weighting preserves within-group advantage ratios and, when the
base advantages are centered, their zero mean. It intentionally changes the
relative emphasis across groups.

\begin{figure}[h]
    \centering
    \includegraphics[width=0.72\linewidth]{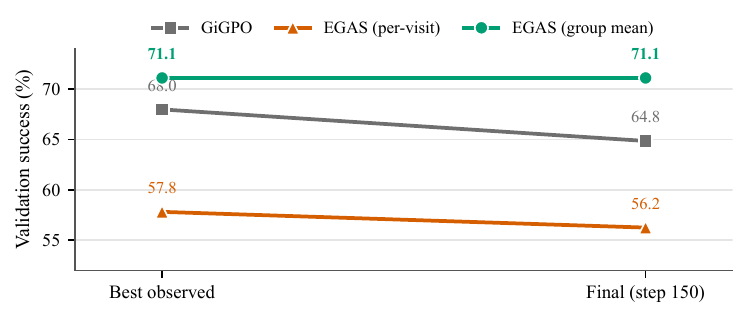}
    \caption{Group-mean versus per-visit potential-improvement weighting
    on ALFWorld with Qwen3-4B. The plot reports both
    best-observed and final validation success; GiGPO is the unweighted
    reference. Group-mean weighting achieves the highest final success in
    this comparison.}
    \label{fig:group-mean-vs-per-visit}
\end{figure}

\paragraph{Empirical sanity check.}
Figure~\ref{fig:group-mean-vs-per-visit} compares group-mean and per-visit
potential-improvement weighting under the same ALFWorld Qwen3-4B training
setup, with GiGPO as the unweighted reference. Group-mean weighting reaches
$71.1\%$ best-observed and final success. Per-visit weighting reaches $57.8\%$
and ends at $56.2\%$, compared with $68.0\%$ and $64.8\%$ for GiGPO. This
comparison supports using a shared group weight, which preserves the signs
and relative proportions of within-group advantages rather than rescaling
each visit independently.

\subsection{Posterior Interpretation of the Auxiliary Preference Signal}

For a fixed decision, suppress the time index and consider a successful
executed trajectory with $y=R(\tau)=1$. Define a latent pairwise
label $Y_{iJ}=+1$ if $q_i>q_J^+$ and $Y_{iJ}=-1$ otherwise. Equation~(\ref{eq:ppa-target})
then satisfies
\begin{equation}
    A_{iJ}^{\mathrm{aux}}
    =\mathbb E[Y_{iJ}\mid\memory_k,y=1].
\end{equation}
The signal is positive when the experience-pool posterior favors the
unexecuted candidate and negative when it favors the selected action; values
near zero provide little directional preference. It is therefore a posterior mean of
a latent pairwise comparison, not an observed counterfactual return for the
unexecuted action.

\subsection{Auxiliary Weight Scaling}
\label{app:ppa-weight}

We set the auxiliary coefficient as
\begin{equation}
    \lambda_{\mathrm{aux}}=\frac{\lambda_0}{K},
    \label{eq:ppa-weight-scaling}
\end{equation}
where $\lambda_0$ controls the base strength of the auxiliary objective and
$K$ is the candidate-set size. The two losses are normalized separately.
The $1/K$ scaling further reduces the auxiliary coefficient as the candidate
count increases, limiting the weight assigned to experience-derived
preferences. At fixed $\lambda_0$, varying $K$ changes both the
candidate count and the auxiliary coefficient.

\subsection{What Time Decay Controls}

Under the update rule in Eq.~(\ref{eq:memory-decay}), one unit of success or
failure evidence contributes pseudo-count mass $\rho^d=2^{-d/H}$ after $d$
successful updates.
Its cumulative mass over future experience-pool snapshots is the geometric sum
$\sum_{d=0}^{\infty}\rho^d=(1-\rho)^{-1}$. Thus, $H$ is the evidence
half-life and determines how quickly historical evidence decays.

\section{Implementation Details}
\label{app:implementation}

\subsection{Training Details}

Table~\ref{tab:training-details} reports the environment-specific settings for
\method{} and the controlled GiGPO runs. Each task group contains eight
trajectories for the same task: four standard and four EGAS-enabled
trajectories for \method{}, or eight standard trajectories for GiGPO. Each
setting is trained for $150$ optimizer updates.

\begin{table}[h]
\caption{Training and rollout configuration. Micro-batch sizes are reported
per GPU. ``Mean--std'' and ``mean'' denote the GiGPO within-group advantage
normalization modes.}
\label{tab:training-details}
\centering
\footnotesize
\setlength{\tabcolsep}{3.1pt}
\renewcommand{\arraystretch}{1.08}
\begin{tabular}{@{}lccc@{}}
\toprule
Setting & ALFWorld & WebShop & Sokoban \\
\midrule
Backbone & \shortstack{Qwen3-1.7B-Instruct\\Qwen3-4B-Instruct-2507} &
\shortstack{Qwen3-1.7B-Instruct\\Qwen3-4B-Instruct-2507} &
Qwen3-VL-4B-Instruct \\
Task groups / update & 16 & 16 & 32 \\
Trajectories / group & 8 & 8 & 8 \\
Training updates & 150 & 150 & 150 \\
Max. environment steps & 50 & 15 & 15 \\
Observation history & 2 & 2 & 2 \\
Max. prompt length & 2048 & 4096 & 1024 \\
Max. response length & 512 & 512 & 512 \\
PPO mini-batch & 256 & 64 & 64 \\
Actor micro-batch & 32 & 8 & 8 \\
Log-prob. micro-batch & 32 & 16 & 16 \\
GiGPO normalization & Mean--std & Mean & Mean \\
\bottomrule
\end{tabular}
\end{table}

Across environments, we use AdamW with an actor learning rate of $10^{-6}$,
weight decay $0.01$, and gradient clipping at $1.0$. The token-level PPO
objective uses a clip ratio of $0.2$, one optimization epoch per update,
discount $\gamma=0.95$, and KL coefficient $0.01$~\citep{schulman2017proximal}.
Training actions are sampled at temperature $1.0$, and an invalid-action
penalty of $0.1$ is applied consistently across controlled runs. Training uses
two NVIDIA B300 GPUs with tensor parallelism of two. All Qwen3 models are run
with thinking mode disabled. Validation is performed before training and every five
updates.

For \method{}, we set $K=8$, use $H=50$ in the decay rule of
Eq.~(\ref{eq:memory-decay}), and set $m=3$ and $B_{\mathrm{int}}=2$.
Candidate actions are selected by their posterior mean under the time-decayed
experience pool. We use $64$ Monte Carlo samples to estimate $\kappa_t$, set
$\lambda_0=0.05$, and scale the auxiliary coefficient as
$\lambda_{\mathrm{aux}}=\lambda_0/K$.

\paragraph{Clipped policy losses.}
\label{app:policy-clipping}
We apply PPO clipping and dual clipping to both policy losses in
Eq.~(\ref{eq:policy-losses})~\citep{schulman2017proximal,ye2020mastering}.
For a token-level probability ratio $r$ and a fixed advantage $A$, define
\begin{equation}
\begin{aligned}
    \ell_{\mathrm{PPO}}(r,A)
    &=\max\!\left\{-rA,
        -\clip(r,1-\epsilon_{\mathrm{low}},1+\epsilon_{\mathrm{high}})A\right\},\\
    \ell_{\mathrm{dual}}(r,A)
    &=\begin{cases}
        \min\!\left\{\ell_{\mathrm{PPO}}(r,A),-cA\right\}, & A<0,\\
        \ell_{\mathrm{PPO}}(r,A), & A\ge0.
      \end{cases}
\end{aligned}
\label{eq:dual-clipped-token-loss}
\end{equation}
These are loss-minimization forms. We use
$\epsilon_{\mathrm{low}}=\epsilon_{\mathrm{high}}=0.2$ and $c=3$.
Here, $\clip$ truncates the ratio to $[0.8,1.2]$ in the clipped term;
the additional dual clip caps the token loss at $-cA$ when $A<0$.
Using Eq.~(\ref{eq:dual-clipped-token-loss}), the implemented policy losses are
\begin{equation}
\begin{aligned}
    \mathcal L_{\mathrm{base}}(\theta)
    &=\mathbb E_{\mathrm{base}}\!\left[
        \ell_{\mathrm{dual}}\!\left(r_{t,\ell}(\theta),\widetilde A_t\right)
      \right],\\
    \mathcal L_{\mathrm{aux}}(\theta)
    &=\mathbb E_{\mathrm{aux}}\!\left[
        \ell_{\mathrm{dual}}\!\left(r_{t,i,\ell}(\theta),A_{t,iJ}^{\mathrm{aux}}\right)
      \right].
\end{aligned}
\label{eq:clipped-policy-losses}
\end{equation}
The expectations in Eq.~(\ref{eq:clipped-policy-losses}) use the same token
masks as the unclipped losses: valid response tokens for the base loss and
executable-action tokens of eligible unexecuted candidates for the auxiliary
loss. Each loss is normalized by its own valid-token count over the PPO
mini-batch; the auxiliary loss is zero when no eligible tokens are present.
We combine the two losses using $\lambda_{\mathrm{aux}}=\lambda_0/K$ as in
Eq.~(\ref{eq:total-loss}).

\subsection{Evaluation Protocol}

At each checkpoint, we freeze the policy, disable EGAS action selection, and
sample one response per decision at temperature $0.4$. Evaluation uses $128$
episodes for ALFWorld and Sokoban and $256$ for WebShop, processed as two
batches of $128$. Episode horizons follow Table~\ref{tab:training-details}.
ALFWorld and Sokoban report binary task success, whereas WebShop reports both
binary purchase success and normalized task score. The ALFWorld average weights
episodes equally, with task-type columns computed on their corresponding
subsets.

\subsection{Dataset Splits}

Table~\ref{tab:dataset-splits} summarizes how each environment separates
training from evaluation. The data files initialize environment instances
rather than fixing task identities; tasks are sampled when the environment is
reset. We therefore enforce separation through the environment-level splits
shown below. For WebShop, $N$ denotes the total number of available shopping
goals.

\begin{table}[h]
\caption{Training and evaluation data usage. Counts in the last column are
evaluation episodes per checkpoint.}
\label{tab:dataset-splits}
\centering
\scriptsize
\setlength{\tabcolsep}{2.8pt}
\renewcommand{\arraystretch}{1.12}
\resizebox{\linewidth}{!}{\begin{tabular}{@{}lp{0.29\linewidth}p{0.35\linewidth}c@{}}
\toprule
Environment & Training source & Evaluation source & Episodes \\
\midrule
ALFWorld & Official \texttt{train} games & Official in-distribution
\texttt{valid\_seen} games & 128 \\
WebShop & Goal indices $500,\ldots,N-1$ in the 1,000-product catalog &
Held-out goal indices $0,\ldots,499$ from the same catalog & 256 \\
Sokoban & Procedurally generated $6\times6$ one-box rooms with reset seeds in
$[0,2^{16}-1)$ & Procedurally generated rooms with disjoint reset seeds in
$[2^{16},2^{32}-1)$ & 128 \\
\bottomrule
\end{tabular}}
\end{table}

\subsection{Experience-Pool Key Construction and Normalization}
\label{app:memory-keys}

Each experience-pool entry is indexed by a task, state, and action tuple
$(u,z_t,\bar a_t)$. Here, $\bar a_t$ is the normalized key corresponding to
the executable action $a$ used in Section~\ref{sec:method}. Its construction
follows three principles.

\textbf{Task isolation.}
The task key $u$ prevents outcomes from different tasks from being pooled.
Thus, identical observations and actions in two tasks still correspond to
different experience-pool entries.

\textbf{Prompt-independent state identity.}
The state key $z_t$ is constructed from the environment-provided observation
anchor rather than the complete model prompt. Prompt templates and appended
action history therefore do not create different keys for the same observable
state.

\textbf{Executable-action identity.}
The action key $\bar a_t$ is constructed from the action accepted by the
environment projection, rather than the complete model response. Responses
that execute the same action therefore share their outcome evidence.

After these projections, text keys are lowercased, stripped, and reduced to
single spaces; structured observations are first serialized deterministically.
These operations define $z_t=\phi(o_t^{\mathrm{anchor}})$ and
$\bar a_t=\psi(a_t)$.

For ALFWorld, $u$ is the game-file identifier, $z_t$ is the current textual
observation, and $\bar a_t$ is an admissible textual command. WebShop uses the
goal index, current formatted page observation, and a projected
\texttt{search[...]} or \texttt{click[...]} action. Sokoban uses the reset seed,
the current board observation, and the projected movement action.

For example, an ALFWorld observation
\texttt{``You are in the kitchen.~~You see a Fridge 1.''} is normalized to
\texttt{``you are in the kitchen. you see a fridge 1.''}. A response
\texttt{<action>~~OPEN~~Fridge 1~~</action>} is first projected by the
environment and then stored as the action key \texttt{``open fridge 1''}.
Responses that project to this same executable command therefore share one
action key. This normalization removes formatting variation but does not perform
semantic matching; differently worded equivalent observations may still form
different keys.

\begingroup
Training repeatedly samples ALFWorld games and WebShop goals from finite
training sets; Sokoban reset seeds are sampled from the bounded training
range in Table~\ref{tab:dataset-splits}. These task keys identify environment
instances, not the random seed used to sample policy responses. Evidence
is reused across updates only when the same task key recurs and the
normalized observation and executable-action keys match.
\par
\endgroup

\paragraph{Time-decayed evidence update.}
Let $e=(u,z_t,\bar a_t)$ denote an experience-pool entry, and let
$\Delta S_k(e)$ and $\Delta F_k(e)$ denote the success and failure evidence
committed after training update $k$. On each successful optimizer update, we
apply
\begin{equation}
\begin{aligned}
\widetilde S_{k+1}(e)
    &= \rho\,\widetilde S_k(e) + \Delta S_k(e),\\
\widetilde F_{k+1}(e)
    &= \rho\,\widetilde F_k(e) + \Delta F_k(e),
\end{aligned}
\qquad
\rho = 2^{-1/H}.
\label{eq:memory-decay}
\end{equation}
Thus, evidence that is $d$ successful updates old has weight
$\rho^d=2^{-d/H}$. We implement this update lazily by storing each entry's most
recent update index.

The auxiliary loss is applied only to tokens corresponding to the executable
action; a candidate is used only when this span can be mapped reliably.

\section{Environment Prompts}
\label{app:prompts}
\method{} and GiGPO use the same environment templates, controlling for prompt
design so that the comparison isolates differences in data collection and
learning.
Placeholders in braces are filled
from the current environment state. For ALFWorld and WebShop, the first
decision omits the history block; later decisions include the two most recent
observation--action pairs, as specified by Table~\ref{tab:training-details}.
The visual Sokoban prompt contains the current image without textual action
history. Although the prompts request brief task reasoning in the response,
all models are run with their built-in thinking mode disabled.

\subsection{ALFWorld}

ALFWorld provides the current text observation and admissible-action set. The
task appears in the reset observation and is inserted explicitly as
\texttt{\{task\_description\}} at subsequent decisions.

\begin{promptbox}{ALFWorld Interaction Prompt}
You are an expert agent operating in the ALFRED Embodied Environment. Your task is to: {task_description}
Prior to this step, you have already taken {step_count} step(s). Below are the most recent {history_length} observations and the corresponding actions you took: {action_history}
You are now at step {current_step} and your current observation is: {current_observation}
Your admissible actions of the current situation are: [{admissible_actions}].

Now it's your turn to take an action.
You should first reason step-by-step about the current situation.
Once you've finished your reasoning, you should choose an admissible action for current step and present it within <action> </action> tags.
\end{promptbox}

\subsection{WebShop}

WebShop exposes the shopping instruction, current page observation, and legal
search or click actions. Both model scales use the same prompt body:

\begin{promptbox}{WebShop Prompt Body}
You are an expert autonomous agent operating in the WebShop e-commerce environment.
Your task is to: {task_description}.
Prior to this step, you have already taken {step_count} step(s). Below are the most recent {history_length} observations and the corresponding actions you took: {action_history}
You are now at step {current_step} and your current observation is: {current_observation}.
Your admissible actions of the current situation are:
[
{available_actions}
].
\end{promptbox}

\begin{promptbox}{WebShop Output Instruction --- Qwen3-1.7B-Instruct}
Now it's your turn to take one action for the current step.
You should first reason step-by-step about the current situation, then think carefully which admissible action best advances the shopping goal.
Once you've finished your reasoning, you should choose an admissible action for current step and present it within <action> </action> tags.
\end{promptbox}

\begin{promptbox}{WebShop Output Instruction --- Qwen3-4B-Instruct-2507}
Now it's your turn to take one action for the current step.
Reason briefly step-by-step about the current situation and which admissible action best advances the shopping goal. Explain the key evidence for your choice in a short, focused paragraph without copying the task, observation, or action list verbatim.
After your reasoning, output exactly one admissible action within <action> </action> tags.
\end{promptbox}

\subsection{Sokoban}

The Sokoban experiments use Qwen3-VL-4B-Instruct and therefore provide the
board as an image rather than a text grid. The prompt defines the visual
entities, irreversible-push constraint, and four-action interface:

\begin{promptbox}{Sokoban Visual Interaction Prompt}
You are an expert agent operating in the Sokoban environment. Your goal is to push all the boxes onto the target spots. Once all boxes are on the targets, you win!

# Rules
You can only push boxes. You can't pull them, so plan ahead to avoid getting stuck.
You can't walk through or push boxes into walls.
To avoid traps, do not push boxes into corners or against walls where they can't be moved again.

# Visual Elements in the Image
Character: A small, green alien-like figure with two antennae and black eyes. It represents you.
Box: A yellow crate marked with an orange "X" across its front. It is the box you need to push.
Target: A black tile outlined in red, with a small red diamond shape in the center. It marks the destination where a box should be pushed.

# Current Step
Your current observation is shown in the image: <image>
Your admissible actions are ["up", "down", "left", "right"].

Now it's your turn to take one action for the current step.
Briefly consider the current board and choose the admissible action that best advances the boxes toward the targets while avoiding deadlocks. Keep your reasoning concise and focused, and do not restate the board, rules, or action list.
Then immediately output exactly one admissible action within <action> </action> tags.
\end{promptbox}

\section{Illustrative Task and Rollout Trace}
\label{app:rollout-example}

We use a constructed ALFWorld-style walkthrough to illustrate
experience-guided action selection and auxiliary learning. For clarity, the
example uses $K=3$, whereas the experiments use $K=8$. All candidate actions
are freshly sampled from the current policy, and only the selected action is
executed in the environment.

\begin{promptbox}{Worked Example: Clean an Apple and Put It on the Dining Table}
[1. Task]
Put a clean apple on diningtable 1.

[2. Executed trajectory prefix]
Action: <action>go to countertop 1</action>
Observation: On countertop 1, you see apple 1.

Action: <action>take apple 1 from countertop 1</action>
Observation: You pick up apple 1 from countertop 1.

Action: <action>go to sinkbasin 1</action>
Observation: You arrive at sinkbasin 1.

[3. A state with potential improvement]
Current state: At the sink, holding apple 1; the apple is not yet clean.
Initially sampled action: <action>go to diningtable 1</action>

Experience-pool evidence: Earlier executed trajectories provide sufficient
support for the initially sampled action and for cleaning the apple at this
state. The resulting potential improvement is positive, so EGAS retains the
initially sampled action and samples two additional candidate actions.

[4. Candidate actions from the same state -- candidate-set size K = 3]
Candidate 0 | Initially sampled action
  <action>go to diningtable 1</action>
  Move toward the destination before cleaning the apple.

Candidate 1 | Additional candidate action -- SELECTED
  <action>clean apple 1 with sinkbasin 1</action>
  Satisfy the cleaning requirement before moving to the destination.

Candidate 2 | Additional candidate action
  <action>go to fridge 1</action>
  Move to another location while still holding the apple.

Selection: The experience pool assigns Candidate 1 the highest posterior mean
success estimate, so EGAS selects it for execution. Candidates 0 and 2 remain
unexecuted.

[5. Continue the single environment trajectory]
Action: <action>clean apple 1 with sinkbasin 1</action>
Observation: You clean apple 1 using sinkbasin 1.

Action: <action>go to diningtable 1</action>
Observation: You arrive at diningtable 1.

Action: <action>put apple 1 in/on diningtable 1</action>
Observation: You put the clean apple on diningtable 1. Task completed.

[6. Outcome accounting]
In this illustrative continuation, the executed trajectory succeeds.
Only executed state-action pairs receive that terminal outcome and enter
the experience-pool update. The two unexecuted candidates receive no return
and never update the experience pool. Because the executed trajectory
succeeds, they may nevertheless contribute to the auxiliary pairwise
preference objective constructed with the experience pool.
\end{promptbox}

The executed trajectory provides the observed outcome for weighted RL updates
and experience-pool updates. The unexecuted candidates provide additional
learning signals through experience-based pairwise preferences, without
separate downstream trajectories.

\section{Current-Policy Candidates versus Retrieved Historical Actions}
\label{app:injection-ablation}

\method{} uses the experience pool to evaluate candidate actions sampled from
the current policy rather than retrieving a stored action for execution. We
examine this choice on ALFWorld with Qwen3-4B-Instruct-2507. Both \method{}
variants use group-mean potential-improvement weighting, $K=8$, four standard
trajectories, and four EGAS-enabled trajectories. Standard \method{} selects
only among the $K$ current-policy candidates. The retrieval variant appends at
most one supported admissible historical action with the highest posterior
mean, yielding up to $K+1$ candidates before deduplication. GiGPO is included
as the controlled baseline without EGAS.

\begin{figure}[t]
    \centering
    \includegraphics[width=0.8\linewidth]{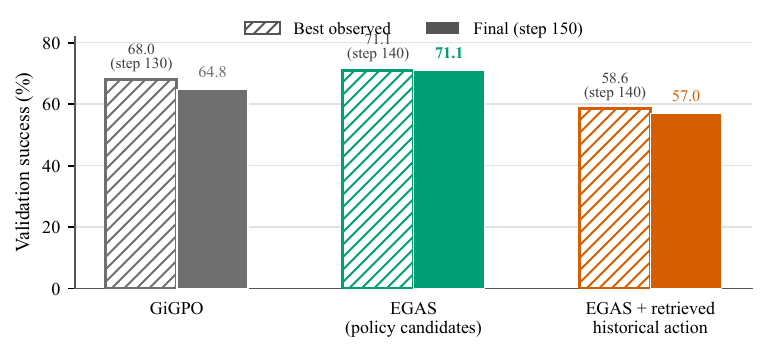}
    \caption{Retrieved-action ablation on ALFWorld with
    Qwen3-4B-Instruct-2507. Hatched bars show best-observed validation
    success, with the corresponding training step in parentheses; solid bars
    show final success at step 150. GiGPO is the controlled baseline without
    EGAS. Standard \method{} restricts selection to candidates sampled from
    the current policy. Appending a retrieved historical action reduces both
    best-observed and final success in this controlled run.}
    \label{fig:historical-action-injection}
\end{figure}

Despite allowing an additional retrieved candidate, the retrieval variant
performs worse. Standard \method{} reaches $71.1\%$ best-observed and final
success, whereas the retrieval variant reaches $58.6\%$ and $57.0\%$,
respectively. Its final success is $14.1$ percentage points below standard
\method{} and $7.8$ points below GiGPO.

This controlled run supports using the experience pool as an evaluator of current-policy candidates rather than as an action-retrieval policy. One
possible explanation is that retrieving a historical action bypasses the
current policy distribution. Even when the action remains admissible and has a
high posterior mean in the experience pool, it may be less compatible with the
current policy or with distinctions omitted by the normalized state key.

\clearpage
\FloatBarrier

\raggedbottom
\section{Multi-Seed Results}
\label{app:multi-seed}

\begingroup
We evaluate GiGPO and GiGPO+\method{} using six training seeds per setting,
including three initial runs and three additional runs for each method.
Table~\ref{tab:multi-seed-main} reports the complete results for seeds
0--5 on ALFWorld, WebShop, and Sokoban; Table~\ref{tab:multi-seed-summary}
reports the cross-seed means, sample standard deviations, and confidence
intervals. All metrics use the original 0--100 scale, and seed values and
descriptive summaries are reported to two decimal places.

We use training runs as the statistical units, with $n=6$ per method in
each setting. The two-sided 95\% Student's $t$ confidence interval for
each method's mean is
\[
    \bar x\pm t_{0.975,5}\frac{s}{\sqrt{6}},
    \qquad t_{0.975,5}\approx2.571,
\]
where $s$ is the sample standard deviation.
For the main-result comparisons, we define
$\Delta=\bar x_{\mathrm{EGAS}}-\bar x_{\mathrm{GiGPO}}$ and apply
independent-samples, two-sided Welch $t$-tests. The approximate 95\%
confidence interval for each difference is
\[
    \Delta\pm t_{0.975,\nu}
    \sqrt{\frac{s_{\mathrm{EGAS}}^2}{6}
          +\frac{s_{\mathrm{GiGPO}}^2}{6}},
    \qquad
    \nu=
    \frac{\left(s_{\mathrm{EGAS}}^2/6+s_{\mathrm{GiGPO}}^2/6\right)^2}
         {\left(s_{\mathrm{EGAS}}^2/6\right)^2/5
          +\left(s_{\mathrm{GiGPO}}^2/6\right)^2/5},
\]
using Welch--Satterthwaite degrees of freedom $\nu$.
We apply Holm correction to the seven main-result comparisons in
Table~\ref{tab:multi-seed-differences} and report both unadjusted and
adjusted $p$-values. The confidence intervals are pointwise and are not
adjusted for multiple comparisons. The component ablations use three paired training seeds.
\par
\endgroup

\begin{table}[H]
\caption{Complete main results across six training seeds per method. All metrics use the original 0--100 scale.}
\label{tab:multi-seed-main}
\centering
\scriptsize
\setlength{\tabcolsep}{2.3pt}
\renewcommand{\arraystretch}{1.08}
\begin{tabular}{@{}lllrrrrrr@{}}
\toprule
Setting & Metric & Method & Seed 0 & Seed 1 & Seed 2 & Seed 3 & Seed 4 & Seed 5 \\
\midrule
ALFWorld--1.7B & Success & GiGPO & 50.00 & 60.16 & 55.47 & 49.21 & 49.21 & 52.34 \\
ALFWorld--1.7B & Success & GiGPO+\method{} & 60.16 & 64.84 & 59.38 & 61.71 & 60.16 & 64.84 \\
\addlinespace[2pt]
ALFWorld--4B & Success & GiGPO & 64.84 & 62.50 & 63.28 & 60.16 & 61.71 & 60.93 \\
ALFWorld--4B & Success & GiGPO+\method{} & 71.10 & 70.30 & 73.40 & 70.30 & 71.10 & 71.88 \\
\addlinespace[2pt]
WebShop--1.7B & Score & GiGPO & 80.66 & 76.39 & 77.68 & 73.40 & 74.05 & 73.82 \\
WebShop--1.7B & Score & GiGPO+\method{} & 80.20 & 80.90 & 77.10 & 81.20 & 81.60 & 82.01 \\
\addlinespace[2pt]
WebShop--1.7B & Success & GiGPO & 62.89 & 49.61 & 51.56 & 54.29 & 52.73 & 54.68 \\
WebShop--1.7B & Success & GiGPO+\method{} & 64.50 & 65.20 & 61.72 & 66.40 & 65.23 & 63.28 \\
\addlinespace[2pt]
WebShop--4B & Score & GiGPO & 86.19 & 86.91 & 87.72 & 88.76 & 84.33 & 84.91 \\
WebShop--4B & Score & GiGPO+\method{} & 89.60 & 88.40 & 88.20 & 90.34 & 92.31 & 92.10 \\
\addlinespace[2pt]
WebShop--4B & Success & GiGPO & 78.91 & 73.83 & 80.08 & 75.00 & 71.48 & 71.48 \\
WebShop--4B & Success & GiGPO+\method{} & 80.50 & 79.30 & 79.70 & 82.42 & 82.81 & 83.98 \\
\addlinespace[2pt]
Sokoban--VL-4B & Success & GiGPO & 75.00 & 76.56 & 81.25 & 78.91 & 78.13 & 78.13 \\
Sokoban--VL-4B & Success & GiGPO+\method{} & 80.50 & 85.90 & 89.80 & 89.06 & 89.06 & 89.84 \\
\bottomrule
\end{tabular}
\end{table}

\begin{table}[H]
\caption{Cross-seed means, sample standard deviations, and two-sided 95\% confidence intervals for each method, with six training runs per method in each setting. Intervals use Student's $t$ method with five degrees of freedom.}
\label{tab:multi-seed-summary}
\centering
\scriptsize
\setlength{\tabcolsep}{3pt}
\renewcommand{\arraystretch}{1.08}
\begin{tabular}{@{}llrlrl@{}}
\toprule
Setting & Metric & \shortstack{GiGPO\\Mean $\pm$ SD} & GiGPO 95\% CI & \shortstack{GiGPO+\method{}\\Mean $\pm$ SD} & \shortstack{GiGPO+\method{}\\95\% CI} \\
\midrule
ALFWorld--1.7B & Success & $52.73\pm 4.36$ & $[48.15, 57.31]$ & $61.85\pm 2.44$ & $[59.29, 64.41]$ \\
ALFWorld--4B & Success & $62.24\pm 1.69$ & $[60.47, 64.01]$ & $71.35\pm 1.17$ & $[70.12, 72.57]$ \\
WebShop--1.7B & Score & $76.00\pm 2.83$ & $[73.03, 78.97]$ & $80.50\pm 1.78$ & $[78.64, 82.37]$ \\
WebShop--1.7B & Success & $54.29\pm 4.60$ & $[49.46, 59.12]$ & $64.39\pm 1.66$ & $[62.65, 66.13]$ \\
WebShop--4B & Score & $86.47\pm 1.68$ & $[84.71, 88.23]$ & $90.16\pm 1.77$ & $[88.30, 92.02]$ \\
WebShop--4B & Success & $75.13\pm 3.66$ & $[71.28, 78.98]$ & $81.45\pm 1.89$ & $[79.47, 83.43]$ \\
Sokoban--VL-4B & Success & $78.00\pm 2.12$ & $[75.77, 80.22]$ & $87.36\pm 3.66$ & $[83.52, 91.20]$ \\
\bottomrule
\end{tabular}
\end{table}

\begin{table}[H]
\caption{Mean main-result differences, GiGPO+\method{} minus GiGPO, with pointwise approximate 95\% Welch confidence intervals and independent-samples, two-sided Welch $t$-tests. Success differences are in percentage points; score differences use the original score scale. Holm correction is applied jointly to these seven comparisons.}
\label{tab:multi-seed-differences}
\centering
\scriptsize
\setlength{\tabcolsep}{4pt}
\renewcommand{\arraystretch}{1.08}
\begin{tabular}{@{}llrlrr@{}}
\toprule
Setting & Metric & \shortstack{Mean difference\\$\Delta$} & 95\% CI for $\Delta$ & \shortstack{Two-sided\\$p$-value} & \shortstack{Holm-adjusted\\$p$-value} \\
\midrule
ALFWorld--1.7B & Success & $+9.12$ & $[4.40, 13.84]$ & $0.00219$ & $0.01017$ \\
ALFWorld--4B & Success & $+9.11$ & $[7.21, 11.01]$ & $0.00000195$ & $0.00001364$ \\
WebShop--1.7B & Score & $+4.50$ & $[1.38, 7.62]$ & $0.01011$ & $0.01259$ \\
WebShop--1.7B & Success & $+10.09$ & $[5.26, 14.93]$ & $0.00203$ & $0.01017$ \\
WebShop--4B & Score & $+3.69$ & $[1.47, 5.91]$ & $0.00411$ & $0.01232$ \\
WebShop--4B & Success & $+6.32$ & $[2.39, 10.25]$ & $0.00630$ & $0.01259$ \\
Sokoban--VL-4B & Success & $+9.36$ & $[5.38, 13.35]$ & $0.00063$ & $0.00377$ \\
\bottomrule
\end{tabular}
\end{table}

\begingroup
Across the six training seeds, GiGPO+\method{} achieved higher mean
performance than GiGPO in all seven comparisons
(Table~\ref{tab:multi-seed-differences}). All seven differences were
statistically significant after Holm correction ($p<0.05$).
\par
\endgroup

\FloatBarrier

\subsection{Multi-Seed Component Ablations}

\begingroup
Tables~\ref{tab:multi-seed-ablations} and~\ref{tab:multi-seed-ablation-paired}
extend the component ablations to paired seeds 0--2 on ALFWorld with
Qwen3-1.7B-Instruct. Full \method{} outperforms every variant in each seed.
The paired intervals for random selection, no potential weighting, and
no auxiliary preference are entirely above zero; the intervals for
random states and no time decay include zero.
\par
\endgroup

\begin{table}[H]
\caption{Component ablations on ALFWorld with Qwen3-1.7B-Instruct across seeds 0--2. Success is reported in percent, with sample SD and approximate 95\% CIs for the mean.}
\label{tab:multi-seed-ablations}
\centering
\footnotesize
\setlength{\tabcolsep}{3pt}
\renewcommand{\arraystretch}{1.08}
\begin{tabular}{@{}lrrrrl@{}}
\toprule
Variant & Seed 0 & Seed 1 & Seed 2 & Mean $\pm$ SD & 95\% CI \\
\midrule
Full \method{} & 60.16 & 64.84 & 59.38 & $61.46\pm 2.95$ & $[54.12, 68.80]$ \\
Random states & 54.69 & 55.47 & 58.59 & $56.25\pm 2.06$ & $[51.12, 61.38]$ \\
Random selection & 43.75 & 45.31 & 42.97 & $44.01\pm 1.19$ & $[41.05, 46.97]$ \\
No time decay & 53.13 & 50.78 & 53.91 & $52.61\pm 1.63$ & $[48.56, 56.65]$ \\
No potential weighting & 52.34 & 54.69 & 50.78 & $52.60\pm 1.97$ & $[47.71, 57.49]$ \\
No auxiliary preference & 49.22 & 53.91 & 52.34 & $51.82\pm 2.39$ & $[45.89, 57.75]$ \\
\bottomrule
\end{tabular}
\end{table}

\begin{table}[H]
\caption{Paired success differences between full \method{} and component ablations, in percentage points. Intervals are pointwise approximate 95\% CIs.}
\label{tab:multi-seed-ablation-paired}
\centering
\footnotesize
\setlength{\tabcolsep}{6pt}
\renewcommand{\arraystretch}{1.08}
\begin{tabular}{@{}lrl@{}}
\toprule
Comparison & Mean difference (pp) & Paired 95\% CI \\
\midrule
Full \method{} $-$ Random states & $+5.21$ & $[-5.46, 15.88]$ \\
Full \method{} $-$ Random selection & $+17.45$ & $[12.98, 21.92]$ \\
Full \method{} $-$ No time decay & $+8.85$ & $[-2.51, 20.22]$ \\
Full \method{} $-$ No potential weighting & $+8.86$ & $[5.91, 11.80]$ \\
Full \method{} $-$ No auxiliary preference & $+9.64$ & $[4.05, 15.22]$ \\
\bottomrule
\end{tabular}
\end{table}

\FloatBarrier

\end{document}